\documentclass[sigplan,10pt]{acmart}
\usepackage{booktabs}
\usepackage{graphicx}
\usepackage{amsmath}
\usepackage{xspace}
\usepackage{tcolorbox}

\newcommand{\Rsq}{\ensuremath{R^2}}
\newcommand{\Tstep}{\ensuremath{T_{\mathrm{step}}}}
\newcommand{\Cw}{\ensuremath{C_w}}
\newcommand{\Cd}{\ensuremath{C_d}}
\newcommand{\Ce}{\ensuremath{C_e}}
\newcommand{\Eexp}{\ensuremath{E}}
\newcommand{\dw}{\texttt{D+W}\xspace}
\newcommand{\dwe}{\texttt{D+W+E}\xspace}
\usepackage{amsthm}
\newtheorem{proposition}{Proposition}
\newtheorem{corollary}{Corollary}
\newtheorem{assumption}{Assumption}
\usepackage{dblfloatfix}

\begin{document}

\title{Routing the Speculation: Expert-Activation Footprint as a Missing Dimension in MoE Speculative Decoding}

\author{Farhoud Jafari Kaleibar}
\affiliation{\institution{York University}\city{Toronto}\country{Canada}}
\author{Amr M. Zaki}
\affiliation{\institution{York University}\city{Toronto}\country{Canada}}
\author{Honggeun Ji}
\affiliation{\institution{York University}\city{Toronto}\country{Canada}}
\author{Marin Litoiu}
\affiliation{\institution{York University}\city{Toronto}\country{Canada}}

\renewcommand{\shortauthors}{Jafari Kaleibar and Litoiu}

\begin{abstract}
Speculative decoding accelerates LLM inference by verifying a tree of draft
tokens in one target forward pass, and every serving system that sizes that
tree relies on a cost model for verification. For dense models this cost is
accurately linear in the number of draft tokens; we show it \emph{breaks} for
Mixture-of-Experts (MoE) targets, where verify cost is governed by the tree's
\emph{expert-activation footprint}---how many distinct experts its tokens route
to---because the grouped expert GEMM pays for every activated expert, not per
token. A token-count model therefore mis-prices width and mis-ranks tree shapes
under load. Measuring the footprint directly inside a production stack (SGLang), a single footprint term lifts within-operating-point cost-model \Rsq from $0.78$ to $0.92$ and collapses the fitted width cost by a median of $76\%$;
the footprint is itself load-dependent through verify-batch coalescing. A
cost-model-driven tree-shape picker, evaluated across multiple MoE targets and
hardware against static and adaptive baselines (including the stack's built-in
adaptive speculation), improves goodput under load by up to $2\times$ over a
static default and $63\%$ over an architecture-blind budget, while doing no
harm where hardware leaves no headroom. We validate the effect on three MoE
targets spanning ${\sim}7\times$ in activated-expert count, recovering the fit
to $\Rsq\approx0.90$--$0.95$ on all three.
\end{abstract}

\maketitle \makeatletter \fancyhead[LO]{\ACM@linecountL}%
\fancyhead[RE]{\ACM@linecountR}%
\makeatother
\pagestyle{plain}

\section{Introduction}
\label{sec:intro}

Large language models (LLMs) have become the backbone of a broad range of
applications, from conversational assistants and code generation to search,
summarization, and agentic workflows~\cite{brown2020language,matinpour2026evaluation}.
To serve these computationally demanding workloads efficiently at scale, Mixture-of-Experts (MoE) architectures have emerged as the dominant design choice, decoupling total parameter capacity from per-token compute by activating only a sparse subset of experts for any given token~\cite{mu2025comprehensive,zhou2022mixture}. Independently, \emph{speculative decoding} has become the standard
latency-reduction technique in production serving~\cite{leviathan2023fast}; a cheap draft model
proposes a tree of candidate continuations, and the target verifies the
whole tree in a single forward pass, accepting the longest correct prefix~\cite{eagle3}.
Every serving system that uses speculation must decide the \emph{shape} of
that draft tree---its depth $D$ (speculative steps) and width $W$
(candidates per position)---and increasingly does so adaptively, per request
or per load level~\cite{adaserve,eagle2,eagle3,sequoia}. Each of these
decisions rests on a \emph{cost model} for the verification pass: how
expensive is it to verify a tree of a given shape?

Choosing the draft-tree shape is not a one-time tuning decision but a
multi-parameter trade-off with no fixed answer~\cite{xiong2025dyspec,echo}. A deeper or wider tree raises
the expected number of tokens accepted per verification step, but also raises the
cost of that step; the balance that maximizes useful throughput depends on the
depth $D$ and width $W$ of the tree together, on the serving operating
point---batch size $B$ and arrival rate $\lambda$---and on the target model's
architecture. Existing tree-based speculative decoders make this choice in
different ways---fixed multi-branch trees~\cite{medusa,specinfer}, hardware-aware
tree sizing~\cite{sequoia}, and context-adaptive dynamic trees driven by draft
confidence~\cite{eagle2,eagle3}---but each allocates within a budget expressed in
tokens, and load-aware speculative serving likewise adapts the token
budget to the number of active requests~\cite{adaserve}. The same tree shape that
is optimal at light load can be far from optimal under contention, and a shape
tuned for one model need not transfer to another.

A serving system therefore cannot rely on a fixed tree or a hand-tuned heuristic; it needs a cost model that captures how verification cost varies with tree shape and operating point, so that the throughput-maximizing configuration can be identified for a given serving regime. The accuracy of that cost model determines the quality of every such
decision---which is precisely where MoE targets create a problem.
For dense targets, that cost model is well understood and simple~\cite{liu2026speculative,ji2026towards}; the verify
pass is one batched forward over all draft tokens, so its cost is
essentially linear in token count. The entire literature on adaptive tree
construction inherits this assumption---tree ``budgets'' are expressed in
tokens, and optimality proofs assume per-token cost is uniform.

\textbf{This paper's thesis is that the token-count cost model is wrong for
MoE targets, in a way that systematically mis-guides tree-shaping
decisions.} In an MoE layer each token routes to \texttt{top-k} of $N$
experts, and the grouped/fused expert GEMM that implements the layer pays
for every distinct expert that \emph{any} token in the batch touches~\cite{wang2025moe,xie2026less}---the
cost tracks the set of activated experts and their load balance, not the raw
token count. Two draft trees with identical token counts can therefore have
very different verify costs. Crucially, \textbf{widening} a draft tree adds
divergent sibling candidates that tend to route to \emph{different} experts,
inflating the footprint fast; \textbf{deepening} it extends an
already-committed path whose tokens route similarly. A token-count model is
blind to this asymmetry, so it under-prices width and, under load, can lead a configuration policy to select trees that the MoE cannot serve efficiently.

We investigate four research questions:
\begin{itemize}
\item \textbf{RQ1 (measurement \& mechanism).} Can the true
expert-activation footprint of a draft tree---over the full verify batch,
including rejected candidates---be observed inside a CUDA-graph-based serving
stack, and does it explain the MoE width-cost anomaly?
\item \textbf{RQ2 (characterization).} Is the footprint a property of tree
shape alone or of serving load, through what mechanism, and is it stable
enough to model?
\item \textbf{RQ3 (systems impact).} Does selecting the draft-tree shape from
the corrected cost model improve goodput under load beyond existing static and
adaptive baselines?
\item \textbf{RQ4 (generalization).} How well does the proposed expert-aware cost model generalize to previously unseen serving operating points, including larger batch sizes and different arrival rates?
\end{itemize}

\noindent\textbf{Contributions.}
\begin{enumerate}
\item \textbf{A quantitative diagnosis} (RQ1) showing that the
affine token-count cost model, adequate for a dense target of the
same model family ($R^2=0.91$), leaves ${\sim}22\%$ of the
verify-cost variance unexplained on an MoE target ($R^2=0.78$),
while an interaction term recovers only part of this residual
without providing a physical mechanism.
 
\item \textbf{A new empirical verify-cost model for MoE-based
LLMs} (RQ1) that augments token-count cost with the tree's
expert-activation footprint, enabled by a CUDA-graph-safe technique
that measures the routing of the full rejected-inclusive verify
batch.
 
\item \textbf{A characterization of the footprint against load
and batch size} (RQ2), showing it is driven by arrival rate through
verify-batch coalescing and is nearly invariant to the batch cap at
fixed rate, saturating toward the expert ceiling.
 
\item \textbf{A profiling-guided, cost-model-driven tree shape
picker} (RQ3), evaluated comprehensively across multiple MoE targets
and hardware settings and against static and adaptive baselines
(including the serving stack's own adaptive speculation).
 
\item \textbf{A frozen-coefficient generalization study} (RQ4)
showing that the fitted cost model transfers without refitting to six
previously unseen operating points --- batch caps 2--4$\times$ larger
than any in the fitting data, crossed with unseen arrival rates .
\end{enumerate}

The rest of this paper is organized as follows. \S\ref{sec:motivation}
motivates the problem, showing that the token-count verify-cost model is
accurate on dense targets but breaks on MoE. \S\ref{sec:design} derives our
expert-footprint cost model from MoE execution, and \S\ref{sec:method} builds
the cost-model-driven tree-shaping method on top of it. \S\ref{sec:setup}
describes the experimental setup, and \S\ref{sec:eval} evaluates the cost model
and the shaping method across three MoE targets and multiple hardware settings.
\S\ref{sec:related} surveys related work, \S\ref{sec:discuss} discusses
implications, \S\ref{sec:limits} states limitations, and \S\ref{sec:concl} concludes.

\section{Background and Problem Setting}
\label{sec:motivation}

This section establishes the empirical foundation and core motivation for the paper by demonstrating where and why existing speculative decoding models fail on MoE architectures.

\subsection{Mixture-of-Experts architectures}
\label{sec:bg-moe}
A standard (dense) Transformer applies the same feed-forward network (FFN) to
every token, so its per-token compute grows with the model's parameter count.
Mixture-of-Experts (MoE) architectures break this coupling: each FFN layer is
replaced by $N$ parallel \emph{expert} sub-networks and a lightweight
\emph{router} that, for every token, selects only \texttt{top-}$k$ of the $N$
experts to execute~\cite{shazeer2017outrageously,lepikhin2021gshard}. Because
only a small fraction of experts fire per token, an MoE model can hold far more
parameters than a dense model of the same per-token cost, which is why recent
open-weight LLMs increasingly adopt this design~\cite{fedus2022switch,
jiang2024mixtral}. The architectural difference that matters for this paper is
in \emph{execution}: a dense FFN routes all tokens through one shared weight
matrix, whereas an MoE layer is realized as a grouped or fused expert GEMM whose
cost is driven by the \emph{set of experts activated by the batch}---each
activated expert's weights must be staged and its GEMM launched---rather than by
the raw token count. This distinction, invisible in the dense case, is precisely
what makes the token-count verify-cost model fail for MoE targets
(\S\ref{sec:residual}).

\subsection{Speculative decoding and tree drafting}
Autoregressive decoding emits one token per target-model forward pass, so its
latency is bounded by the number of sequential target invocations rather than by
available compute. Speculative decoding~\cite{leviathan2023fast,chen2023} breaks
this bound with a cheap \emph{draft} model that proposes several future tokens,
which the expensive \emph{target} verifies in a single parallel forward pass,
accepting the longest correct prefix and preserving the target's exact output
distribution. Its speedup is governed by the \emph{accepted length}---the expected
number of tokens accepted per verification step---which rises with draft quality
and the number of candidates offered. Because a single linear draft chain is
discarded entirely on the first wrong prediction, tree-based
drafting~\cite{medusa,specinfer,sequoia} instead proposes a \emph{tree} of
candidate continuations rooted at the last committed token, offering multiple
sibling tokens per position and verifying all root-to-node paths at once. The
EAGLE family~\cite{eagle2,eagle3} drafts from the target's own hidden features and,
in its later versions, builds this tree dynamically from draft-model confidence.
A serving system must set two knobs: the tree depth $D$ (how many speculative
steps) and width $W$ (how many candidates per position); larger $D$ and $W$ raise
accepted length but also enlarge the verify batch.

\subsection{The verify-cost model}
Every system that sets $D$ and $W$---statically, per request, or per load
level~\cite{eagle2,eagle3,sequoia,adaserve}---does so against a model of how
expensive verification is as a function of tree shape. For dense target models
this cost model is simple and accurate: a verification pass is a single batched
forward over all tokens in the draft tree, and its cost is essentially linear in
the number of those tokens. Each token flows through the same weights, so
doubling the token count roughly doubles the work, and a serving system can
reason about a tree's cost by counting its tokens. This token-count view is the
implicit or explicit basis of adaptive tree construction: budgets are expressed
in tokens, and allocation and optimality arguments assume a uniform per-token
cost~\cite{adaserve}.

\subsection{Motivation: The token-count model fails on MoE}
\label{sec:residual}
We swept EAGLE3~\cite{eagle3} tree depth and width against measured GPU serving latency for
a dense target (Llama-3.1-8B) and an MoE target (Qwen3-30B-A3B) across a
$4\times3$ batch$\times$rate grid. Defining the
per-step verify cost \Tstep as the median per-token latency times the mean
accepted length, we fit the affine model
\begin{equation}\label{eq:normcost}
    \Tstep = C_0 + \Cd\,D + \Cw\,W
\end{equation}
 as the natural generalization of ``linear in
token count'' that additionally grants width its own coefficient
(Table~\ref{tab:residual}) where $C_0$ is the shape-independent base cost
of a verification pass (the fixed target forward and overhead); and $\Cd$,
$\Cw$ are the fitted marginal costs per unit depth and per unit width,
respectively. 
\begin{figure*}[t]
\centering
\includegraphics[width=0.85\textwidth]{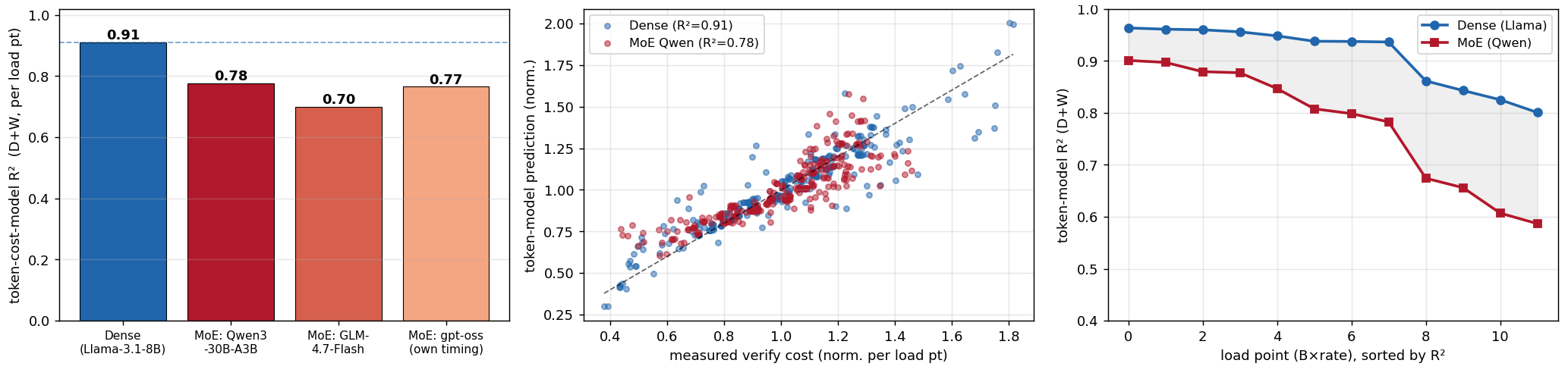}
\caption{The token-count verify-cost model works on dense LLMs
but breaks on MoE. \emph{Left:} \dw fit quality. \emph{Middle:} same testbed,
predicted-vs-measured (normalized per load point)---dense. \emph{Right:} the gap holds at every load point.}
\label{fig:rq1}
\end{figure*}
On dense, affine suffices (the interaction term
adds $+0.01$) but on MoE, affine leaves $22\%$ of variance unexplained, and an
interaction term recovers $8$ of those points---signalling a real MoE-specific
effect, but $D{\cdot}W$ is a product with no physical meaning; it is
curve-fitting, not a mechanism.

\begin{table}[t]
\small
\caption{Token-cost-model fit quality (mean within-load-point \Rsq) for Dense vs MoE based LLM}
\label{tab:residual}
\begin{tabular}{lccc}
\toprule
Target & nodes-only ($D{\cdot}W$) & \dw & $+D{\cdot}W$ \\
\midrule
Dense (Llama-3.1-8B)     & 0.58 & 0.91 & 0.92 \\
MoE (Qwen3-30B-A3B)      & 0.44 & 0.78 & 0.86 \\
\bottomrule
\end{tabular}
\end{table}

Figure~\ref{fig:rq1} decomposes the RQ1 diagnosis into three views. The left
panel reports the headline fit: aggregated per load point, the token cost
model explains measured D+W cost almost perfectly on the dense target,
Llama-3.1-8B (\Rsq{$=$}$0.91$), but drops markedly on every MoE target ---
Qwen3-30B-A3B (\Rsq{$=$}$0.78$), GLM-4.7-Flash (\Rsq{$=$}$0.70$), gpt-oss
(\Rsq{$=$}$0.77$) --- showing the degradation is a property of the MoE
execution regime, not one model or timing source. The middle panel plots
predicted against measured verify cost (normalized per load point): dense
predictions track the diagonal tightly with small, unbiased residuals, while
MoE predictions fan symmetrically about it, indicating variance-dominated
rather than bias-dominated error --- and thus not fixable by recalibrating a
single scaling constant. The right panel sorts load points by per-point
\Rsq{} and shows the gap \emph{widens} with load: the dense curve stays near
its ceiling until the heaviest load, while the MoE curve declines
monotonically to roughly $0.6$, so the token model is least trustworthy
precisely where its cost estimate drives scheduling decisions.

Together these views localize the root cause. A token-count cost model presumes
that verify cost per token is near-constant, which holds for a dense model whose
per-token compute is fixed. Under MoE routing, the set of activated
experts---and hence the compute and memory traffic per token---varies from token
to token and shifts with batch composition and load, injecting exactly the
load-dependent dispersion seen in the middle and right panels. Because the token
model cannot observe this signal, its fit degrades systematically as the MoE
workload intensifies.
This motivates identifying the missing cost term and correcting the model, the
subject of the rest of the paper.



\section{Design: A Verify-Cost Model for MoE Speculation}
\label{sec:design}

We derive the cost model that the rest of the paper validates. The derivation
rests on one physical premise about MoE execution, yields an additive cost form
in which the expert footprint is a separate term, provides a physical explanation for why a token-count model can fail
(\S\ref{sec:picker}).

\subsection{Premise: grouped-expert cost is paid per activated expert}
An MoE layer routes each token to \texttt{top-}$k$ of $N$ experts and is
executed as a grouped or fused expert GEMM~\cite{cai2025survey}. Such a kernel launches work for
every expert that receives at least one token: the expert's weight block must be
staged and its grouped GEMM issued regardless of how many tokens it serves.
Consequently the expert-layer cost of a verification pass scales with the number
of \emph{distinct experts activated} by the verify batch---its activation
footprint $\Eexp$---while attention, KV, and the dense projections scale with the
token count~\cite{wang2025moe}. We take this as the model's sole architectural
assumption; \S\ref{sec:design-cost} below scopes precisely which implementations
and routing regimes it is validated for, rather than claiming it as a universal
property of MoE execution.

\subsection{Cost decomposition from grouped-expert execution}
\label{sec:design-cost}
We derive the cost model by counting the work a verification pass issues. A
verify batch presents $m$ routed tokens, routed independently at each of the
model's MoE layers; we define the resulting expert footprint precisely below
(Eqs.~\ref{eq:cost-layerwise}--\ref{eq:cost-collapse}).

\begin{assumption}[Per-activated-expert cost]
\label{asm:gemm}
In a grouped or fused MoE layer, execution issues work for every expert in
$\mathcal{A}$: each activated expert incurs a fixed staging cost $\gamma$
(weight-block load and grouped-GEMM launch) independent of how many tokens it
serves, plus a per-token compute cost $\beta_{\mathrm{moe}}$. Attention, KV, and
dense projections incur a per-token cost $\beta_{\mathrm{dense}}$, and the pass
has a fixed overhead $\alpha$ (embedding, sampling, launch) independent of the
batch.
\end{assumption}

We treat Assumption~\ref{asm:gemm} as a testable approximation of grouped-GEMM
MoE execution, not a general execution law. It holds when routing is
top-$k$ with no token dropping or capacity-based padding --- the common case
for inference-time MoE, as opposed to training-time capacity-constrained
routing --- and when per-expert weight matrices are GPU-resident, so that
$\gamma$ reflects kernel staging/launch overhead rather than off-device
weight loading. Under these conditions, $\gamma$ is approximately
independent of how many tokens land on each activated expert; this
approximation can break down at high tokens-per-expert, where compute-bound
cost begins to dominate staging cost, or under severe load imbalance across
experts. We validate the approximation empirically
(\S\ref{sec:design-sep}, \S\ref{sec:load}) rather than derive it from
first principles, and we scope our claim accordingly: the cost decomposition
in Eq.~\ref{eq:cost} is validated for grouped-GEMM MoE inference under the
SGLang backend and the routing/capacity regime described above, not claimed
as a property of MoE execution in general.

Expert activation is determined independently at each MoE layer, so we first
state the cost decomposition at layer granularity before aggregating. Let
$\mathcal{M}$ index the model's MoE layers ($|\mathcal{M}|=L$), let $A_\ell$
be the set of experts activated by the verify batch at layer $\ell$, and
define the per-layer footprint $E_\ell = |A_\ell|$. The layer-level cost
decomposition is
\begin{equation}
\label{eq:cost-layerwise}
\Tstep \;=\; \alpha + \beta m + \sum_{\ell\in\mathcal{M}} \gamma_\ell E_\ell,
\end{equation}
where $\gamma_\ell$ is the per-activated-expert staging cost at layer
$\ell$. We further assume $\gamma_\ell = \gamma$ is uniform across layers
--- i.e., staging cost is set by kernel/launch overhead common to the
grouped-GEMM implementation, not by a layer's position in the network. Under
this assumption, Eq.~\ref{eq:cost-layerwise} collapses to
\begin{equation}
\label{eq:cost-collapse}
\sum_{\ell\in\mathcal{M}} \gamma_\ell E_\ell
  = \gamma \sum_{\ell\in\mathcal{M}} E_\ell
  = \gamma L \, \Eexp,
  \qquad \Eexp := \frac{1}{L}\sum_{\ell\in\mathcal{M}} E_\ell,
\end{equation}
recovering $\Ce\Eexp$ with $\Ce = L\gamma$ (Eq.~\ref{eq:cost-derived}) and
$\Eexp$ defined precisely as the \emph{per-layer mean} distinct-expert
count, not a sum, single-layer sample, or union across layers. This is the
quantity we measure directly from SGLang's per-layer routing hooks
(\S\ref{sec:setup}).

Under Assumption~\ref{asm:gemm}, summing the per-token terms over the model's
$L$ MoE layers and substituting the footprint collapse of
Eq.~\ref{eq:cost-collapse} for the expert term, the verify-step cost of a
batch with $m$ tokens and footprint $\Eexp$ is
\begin{equation}
\Tstep \;=\; \underbrace{\alpha}_{\text{fixed}}
\;+\; \underbrace{L\,\beta_{\mathrm{dense}}\, m}_{\text{token-linear}}
\;+\; \underbrace{L\,\beta_{\mathrm{moe}}\, m}_{\text{token-linear}}
\;+\; \underbrace{L\,\gamma\,\Eexp}_{\text{footprint-linear}} 
\label{eq:cost-derived}
\end{equation}
The token count $m$ of an EAGLE-style draft tree is an affine function of its
shape, $m = a_0 + a_D D + a_W W$, so the two token-linear terms collect into a
base, a depth term, and a width term, yielding
\begin{equation}
\Tstep = C_0 + \Cd\,D + \Cw\,W + \Ce\,\Eexp,
\label{eq:cost}
\end{equation}
with $C_0=\alpha+L(\beta_{\mathrm{dense}}{+}\beta_{\mathrm{moe}})a_0$,
$\Cd=L(\beta_{\mathrm{dense}}{+}\beta_{\mathrm{moe}})a_D$,
$\Cw=L(\beta_{\mathrm{dense}}{+}\beta_{\mathrm{moe}})a_W$, and
$\boxed{\Ce=L\gamma}$. Here $C_0$ is the shape-independent base cost of a
verification pass, $\Cd$ and $\Cw$ are the marginal token-side costs of depth and
width, and $\Ce$ is the marginal cost per activated expert. On a dense target
$N{=}1$ (number of experts), so $\Eexp\equiv 1$ is constant and folds into $C_0$: the expert term
disappears and Eq.~\eqref{eq:cost} reduces to the affine token-count model that
fits dense verification well (\S\ref{sec:motivation}). The derivation makes the
paper's claim precise: the expert term is separate and additive because
$\Ce=L\gamma$ multiplies the \emph{footprint} $\Eexp$, a quantity that---unlike
$m$---is not determined by tree shape alone (\S\ref{sec:design-sep}).

\subsection{The expert footprint vs tree shape and load}
\label{sec:design-sep}
The token count $m$ is affine in $(D,W)$, but the footprint $\Eexp$ is not: it
depends on the realized routing distribution of the specific tokens in the batch
and, through $m$, on load. Two consequences
follow for any token-only cost model. First, it must leave a residual on MoE,
since Eq.~\eqref{eq:cost-derived} contains a term $L\gamma\,\Eexp$ that varies
independently of $(D,W)$. Second, because $\Eexp$ grows with both $D$ and $W$, a
least-squares fit of a token-only model loads part of the $\Eexp$ variance onto a
$D{\cdot}W$ interaction, which partially patches the fit with no physical
meaning. \S\ref{sec:explain} confirms both, and that replacing the interaction
with the measured $\Eexp$ removes the residual and collapses $\Cw$.
Consequently, $\Eexp$ should be treated as an execution-dependent state variable rather than as a deterministic function of tree shape.
Equation~\eqref{eq:cost-derived} isolates $\Eexp$ as the load-sensitive term:
under continuous batching, each verification step coalesces the in-flight
requests' draft tokens into one batch of $m$ tokens, and $m$ grows with arrival
rate as requests overlap. We characterize how $\Eexp$ grows with $m$.
We state the saturation law for a single MoE layer's routing. Under the
identically-distributed-across-layers routing assumption implicit in
Eq.~\ref{eq:cost-collapse}, $\mathbb{E}[E_\ell]$ is the same for every layer
$\ell$, so by linearity of expectation the same bound governs $\Eexp$, the
per-layer mean footprint, directly.

\begin{proposition}[Footprint saturation]
\label{prop:sat}
Consider $m$ tokens each routed to $k$ of $N$ experts, and let $p_e$ be the
marginal probability that expert $e$ belongs to a given token's top-$k$ set
(so $\sum_e p_e = k$). We assume only that routing outcomes are independent
\emph{across tokens} for each expert's activation indicator --- i.e., whether
token $i$ selects expert $e$ is independent of whether token $j\neq i$ does,
for fixed $e$. We do \emph{not} assume independence among the $k$ experts
selected \emph{within} a single token's top-$k$ set, which is generally false
under top-$k$ routing; the derivation below does not require it. Under this
assumption, the expected footprint is
\begin{equation}
\mathbb{E}[\Eexp] \;=\; \sum_{e=1}^{N}\Bigl(1-(1-p_e)^{m}\Bigr)
\label{eq:sat-general}
\end{equation}
\end{proposition}

\begin{proof}
Expert $e$ is unactivated iff all $m$ tokens miss it. By the across-tokens
independence assumption (for fixed $e$), this has probability $(1-p_e)^m$;
Eq.~\eqref{eq:sat-general} then follows by linearity of expectation over the
indicators $\mathbf{1}[e\in\mathcal{A}]$ --- linearity holds regardless of any
dependence \emph{between different experts'} indicators within a token, so
the within-token top-$k$ dependence noted above does not affect this step.
The map $x\mapsto 1-(1-x)^m$ is concave on $[0,1]$, so by Jensen, for fixed
$\sum_e p_e=k$ the sum $\sum_e(1-(1-p_e)^m)$ is maximized when all $p_e$ are
equal, i.e.\ at $p_e=k/N$, giving the stated bound. Monotonicity and concavity in
$m$, and the limit $N$, follow from the uniform form. A full proof is given in the supplementary material (Appendix~A).
\end{proof}

\begin{corollary}[Density falls with load]
\label{cor:density}
The experts-per-token density $\mathbb{E}[\Eexp]/m$ is strictly decreasing in
$m$. Hence as load raises the coalesced token count, the footprint grows
sublinearly and each additional token increasingly re-hits already-active
experts.
\end{corollary}

Proposition~\ref{prop:sat} and Corollary~\ref{cor:density} predict, before any
measurement, the saturating $\Eexp$-versus-load curve and the falling density
that \S\ref{sec:load} reports on all three models. The prediction is
qualitative: real routers are non-uniform and correlated across tokens, so the
constants differ and Proposition~\ref{prop:sat} is an upper bound rather than a
point predictor.
These results indicate that a useful cost model must account for the operating-point-dependent footprint rather than treating tree shape as sufficient to determine verification cost.


\section{Cost-Model-Driven Tree Shaping}
\label{sec:method}

The corrected cost model turns draft-tree selection from a fixed hyperparameter into a profiling-guided configuration decision. This section describes the method that consumes the calibrated cost
model of \S\ref{sec:design} and identifies, for a given operating point, the tree shape that maximizes serving throughput.

\subsection{Objective}
Per-request decode goodput is accepted tokens per unit time,
\begin{equation}
G(D,W) \;=\; \frac{\ell(D,W)}{\Tstep(D,W,\Eexp)}
\label{eq:goodput}
\end{equation}
where $\ell(D,W)$ is the shape-only mean accepted length of Eq.~\eqref{eq:accept}
in the numerator and $\Tstep(D,W,\Eexp)$ is the per-step verify cost of
Eq.~\eqref{eq:cost} in the denominator. The numerator is a property of tree shape
alone; the denominator carries the operating point through the footprint
$\Eexp$. At the current $(B,\lambda)$, the method selects the goodput-maximizing
shape
\begin{equation}
(D^\star,W^\star) \;=\; \arg\max_{(D,W)} \; G(D,W)
\label{eq:argmax}
\end{equation}

\subsection{Selection rule}
The method separates an offline fitting step from an online selection step.

\paragraph{Offline: fitting the cost model.}
The cost model of Eq.~\eqref{eq:cost} has coefficients $(C_0,\Cd,\Cw,\Ce)$ that
depend on the operating point. We fit them once
per operating point $(B,\lambda)$ by least squares over the measured
depth$\times$width sweep at that point, joining the footprint $\Eexp$ against
hook-disabled timing (\S\ref{sec:setup}). This produces a small table of fitted
coefficients indexed by $(B,\lambda)$; it is computed once, not at serving time.

\begin{figure*}[t]
\centering
\includegraphics[width=0.65\linewidth]{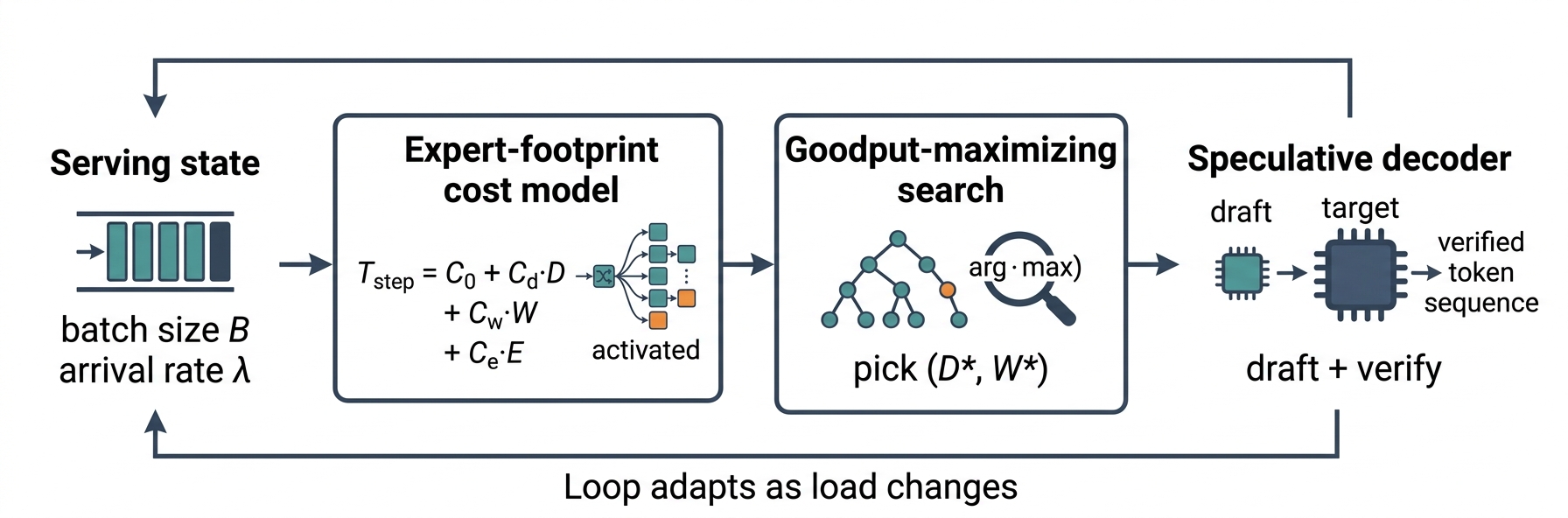}
\caption{Cost-model-driven tree shaping (Proposed Method).}
\label{fig:method}
\end{figure*}

\paragraph{Online: selecting the shape.}
At run time the method does \emph{not} search the measured grid. For the current
$(B,\lambda)$ it retrieves the fitted coefficients, then computes the
goodput-maximizing shape directly from the closed-form objective
Eq.~\eqref{eq:argmax} by a greedy marginal search: starting from the smallest
tree $(1,1)$, it grows whichever axis---depth or width---yields the larger
marginal accepted-length per marginal cost, and stops when neither axis's
marginal exceeds the current tree's average goodput (Figure~\ref{fig:method}).
This is a handful of arithmetic evaluations of $\ell(\cdot)$ and
$\Tstep(\cdot)$---negligible next to a decode step---so the shape can be
recomputed whenever the operating point changes.
The objective is fixed but its optimum is not: because $\Eexp$ and $\Ce$ shift
with $(B,\lambda)$ (\S\ref{sec:design-sep}), the same rule returns a
deeper, narrower, or wider tree as load changes. Under light load the expert term
is small and the method favors larger trees; under heavy load the growing
footprint raises the marginal cost of width first, so the method contracts toward
narrow trees. The method also degrades gracefully to the token-count regime: when
the expert term is constant ($N{=}1$, a dense target), Eq.~\eqref{eq:cost}
reduces to the affine model and Eq.~\eqref{eq:argmax} recovers the shape a
token-budget policy would choose. 

\subsection{Predicting the footprint at serving time}
\label{sec:epredictor}
 
The objective of Eq.~(7) requires the footprint $E$, but $E$ is a
property of a verify batch that exists only \emph{after} a tree shape
has been chosen and executed. A deployable picker therefore cannot
read $E$ from the batch it is about to select; it must predict it.
We predict $E$ from quantities observable before the step, using the
saturation structure established in Proposition~1 and the empirical
finding of \S6.2 that $E$ is governed by the coalesced verify-batch
token count rather than by tree shape directly.
 
The predictor is a two-stage chain,
\[
(D,W,B,\lambda)\;\longrightarrow\;\hat m\;\longrightarrow\;\hat E .
\]
 
\paragraph{Stage 1: coalesced token count.} The token count of a
single draft tree is affine in its shape, $m_{\text{tree}}(D,W) =
a_0 + a_D D + a_W W$ (\S3.2). Under continuous batching, a verify
step coalesces the in-flight requests' trees, so
\begin{equation}
\label{eq:mhat}
\hat m(D,W,B,\lambda) \;=\; n(B,\lambda)\cdot m_{\text{tree}}(D,W),
\end{equation}
where $n(B,\lambda)$ is the mean number of requests whose draft
tokens share a verify step. We fit $n(\cdot)$ empirically on the
calibration sweep as a saturating function of arrival rate capped by
the batch cap, $n(B,\lambda) \approx \min\!\big(B,\; c\,\lambda\big)$
with a single fitted constant $c$; we make no queueing-theoretic
claim beyond this empirical form.
 
\paragraph{Stage 2: footprint from token count.} Proposition~1 gives
the functional form directly. Writing $N_{\text{eff}}$ and
$k_{\text{eff}}$ for fitted \emph{effective} routing parameters,
\begin{equation}
\label{eq:ehat}
\hat E(m) \;=\; N_{\text{eff}}
\left(1-\Bigl(1-\tfrac{k_{\text{eff}}}{N_{\text{eff}}}\Bigr)^{m}\right).
\end{equation}
Because production routers are non-uniform and correlated across
tokens, the fitted $N_{\text{eff}}$ lies below the model's true
expert count; Eq.~(\ref{eq:ehat}) is used as a two-parameter
empirical saturation law whose \emph{form} is supplied by
Proposition~1, not as a first-principles point predictor.
 
\paragraph{Why not fit $E$ on shape directly.} A regression of $E$ on
$(D,W,B,\lambda)$ would fit the calibration grid at least as well but
would memorize that grid. Routing through $\hat m$ keeps the
load-dependence in the one place it was shown to live (\S6.2) and is
what allows the predictor to extrapolate to operating points outside
the fitted range (\S6.4). Both stages are fit once, on the
calibration sweep only, and frozen thereafter.

\section{Experiment Setup}
\label{sec:setup}

\subsection{Serving stack}
All experiments run on SGLang with EAGLE3~\cite{eagle3} speculative decoding across a single-GPU serving setup using NVIDIA A100 (80\,GB), L40S (48\,GB), and RTX Pro 6000 Ada (96\,GB) GPUs, where the latter enables higher batch-size evaluation.

\subsection{Models}
We evaluate one dense control model and three MoE targets, each paired with its own publicly released EAGLE3 draft head, used
without modification (Table~\ref{tab:models}; full provenance in the supplementary
material). The three MoE targets
span ${\sim}7\times$ in activated-expert count and strong-to-weak draft
acceptance (Table~\ref{tab:span}), which lets us separate architectural effects
from model-specific idiosyncrasy; the dense model serves as the control on which
the token-count cost model is expected to hold.

\begin{table}[t]
\centering
\small
\caption{Target models and their type}
\label{tab:models}
\begin{tabular}{ll}
\toprule
Target model & Type \\
\midrule
\texttt{meta-llama/Llama-3.1-8B-Instruct}~\cite{llama3} &
 Dense \\
\texttt{Qwen/Qwen3-30B-A3B-Instruct-2507}~\cite{qwen3} & MoE \\
\texttt{zai-org/GLM-4.7-Flash}~\cite{glm45} &
 MoE \\
\texttt{openai/gpt-oss-20b}~\cite{gptoss} & MoE \\
\bottomrule
\end{tabular}
\end{table}

\subsection{Workloads}
We evaluate three workloads chosen to differ in token-length distribution and
domain: \texttt{code} (HumanEval function
completion)~\cite{chen2021humaneval}, \texttt{summarization} (CNN/DailyMail)~\cite{nallapati2016cnndm,hermann2015cnndm}, and \texttt{contextual/extractive QA}
(SQuAD)~\cite{rajpurkar2016squad}. Using
workloads with distinct acceptance and length profiles guards against a
cost-model result that reflects one corpus's token statistics rather than an
architectural effect.

\subsection{Sweep design}
We sweep the draft-tree shape over depth $D\in\{1,2,3,4,6,8\}$
(\texttt{num\_steps}) and width $W\in\{1,2,4,8\}$ (\texttt{eagle\_topk}), and
the serving operating point over batch cap $B\in\{8 - 128\}$ and Poisson
arrival rate $\lambda\in\{0.5-15\}$ req/s. The full grid is thus $6\times4$
tree shapes at each of operating points (max $288$ cells) per model.
Each grid cell is driven by independent Poisson arrival
traces with distinct seeds; reported quantities are means over
traces, with variability shown where it affects a comparison.

\subsection{Baselines}
\label{sec:baselines}
We compare the proposed picker against four baselines spanning fixed,
budget-based, and adaptive tree-selection strategies. Goodput is per-request
decode throughput.
\begin{itemize}
\item \textbf{B0 (static default).} The best fixed Eagle3~\cite{eagle3} tree shape per model/ hardware
pairing, chosen offline by grid search over average goodput and then held fixed at
runtime, regardless of load:
\[
(D,W) \;=\; \arg\max_{D,W} \;\; \overline{G}(D,W),
\]
where $\overline{G}(D,W)$ is goodput averaged across the evaluated load points for
that model/hardware pairing. 
\item \textbf{B1 --- architecture-blind budget:} the same greedy marginal rule
as our method but driven by a $D{+}W$-only (token-count) cost model. This
isolates the effect of the expert-footprint term from the effect of merely
having an adaptive budget rule, and operationalizes the token-budget assumption
of prior adaptive tree construction~\cite{adaserve} on an MoE target.
\item \textbf{B2 --- SGLang adaptive:} the serving stack's built-in adaptive
speculative decoding~\cite{sglang_adaptive_speculative_decoding}, which adjusts speculation online from
runtime signals.
\item \textbf{EcoSpec.} A cost-aware draft-\emph{token} selection
policy~\cite{xie2026less} that scores candidate draft tokens by acceptance
probability against the marginal number of \emph{new} experts they would
add to the verify batch, favoring paths that reuse already-activated
experts.
\end{itemize}

\subsection{Metrics and cost model}
\label{sec:metrics}
From each cell we record median per-token latency, mean accepted length, and
(under instrumentation) the expert-activation footprint $\Eexp$. The per-step
verify cost $\Tstep$---the latency of one verification iteration---is the
quantity modeled in Eq.~\eqref{eq:cost}. Per-request decode
\emph{goodput} is $1/(\text{per-token latency}) = \ell/\Tstep$, where $\ell$ is
the mean accepted length. Accepted length is a property of tree shape alone: it
is independent of $B$ and $\lambda$ (coefficient of variation ${<}1\%$) and is
well described by
\begin{equation}
\ell(D,W) = L\,\bigl(1 - r^{D}\bigr)\,\bigl(1 + g\,\log_2 W\bigr),
\label{eq:accept}
\end{equation}
where $D$ and $W$ are the tree depth and width, $L$ is the asymptotic accepted
length, $r\in(0,1)$ sets how fast depth saturates, and $g$ scales the weak
logarithmic gain from width. We use Eq.~\eqref{eq:accept} to separate acceptance
(shape-only) from cost (where load enters) when converting latency to a
per-token quantity.

\subsection{Artifact Availability}
\addcontentsline{toc}{section}{Artifact Availability}

The code, configurations, and data used in this paper are available at
\url{https://zenodo.org/records/22942000}.

\section{Evaluation}
\label{sec:eval}

Having derived the cost model (\S\ref{sec:design}), we now validate it and its
consequences empirically. 


\subsection{The Footprint Explains the Cost (RQ1)}
\label{sec:explain}

Our hypothesis is that the missing cost variable is the expert-activation
footprint $\Eexp$: adding $\Eexp$ to the affine model should both explain the MoE
residual and shrink the fitted width coefficient \Cw, because the apparent
cost of width is the cost of the experts width activates. We test this by
fitting the corrected model $\Tstep \sim D + W + E$ over the measured grid,
joining $\Eexp$  against the hook-disabled timing grid.

Table~\ref{tab:anchor} reports goodness-of-fit (\Rsq) for three increasingly
expressive cost-model variants, each fit independently per workload at the
anchor load point $B{=}16,\mathrm{rate}{=}4$. The affine model \dw\
(Eq.~\ref{eq:normcost}) captures the bulk of the variance but leaves
$10$--$20\%$ unexplained. A mechanism-free interaction term $D{\cdot}W$ helps
unevenly --- recovering meaningful fit on \texttt{code}
($0.798\!\to\!0.868$) and \texttt{rag} ($0.893\!\to\!0.942$), but nearly
inert on \texttt{summarization} ($0.876\!\to\!0.879$) --- as expected of a purely
statistical term whose usefulness depends on how far a workload's token
statistics happen to correlate with $D{\cdot}W$.

\dwe\ (this work), which adds the expert-activation footprint term
$\Ce\Eexp$ derived in \S\ref{sec:design-cost}, closes nearly all of the
remaining gap on every workload (\Rsq $\geq 0.947$, versus a maximum of
$0.942$ for the interaction model) and does so \emph{uniformly}, including
on \texttt{summarization} where the interaction term failed. That uniformity is
the key evidence for our central claim: the residual is not
workload-specific noise that any flexible term can absorb, but a
structured, architecture-driven quantity the footprint measures directly.
The result holds beyond this anchor point. Across the full $4\times3$ load
grid (12 points, \texttt{code}), $\Eexp$ improves the fit at \textbf{all 12},
mean \Rsq $0.78\to0.92$, with \Cw collapsing everywhere (median $-76\%$);
the gain is largest at high rate (up to $+0.30$ \Rsq, $-94\%$ on \Cw),
exactly where the token model is weakest and, as \S\ref{sec:picker} shows,
where correcting it most changes the serving decision
(Table~\ref{tab:fullgrid}). Against alternative footprint statistics
(busiest-expert token load, imbalance), distinct-expert count is the
strongest single predictor on the clean-timing grid (mean \Rsq $=0.92$ vs
$0.88$), consistent with grouped-GEMM cost tracking the number of staged
expert weight-blocks.

\begin{table}[t]
\small
\caption{RQ1 at the anchor ($B{=}16,\mathrm{rate}{=}4$).}
\label{tab:anchor}
\begin{tabular}{lccc}
\toprule
Model term & \texttt{HumanEval} & \texttt{CNN/DailyMail} &\texttt{SQuAD}\\
\midrule
\dw (affine)                 & 0.798 & 0.876 &0.893\\
$+D{\cdot}W$ (interaction)   & 0.868 & 0.879 &0.942\\
\dwe (this work)             & \textbf{0.947} & \textbf{0.978}&\textbf{0.99} \\
\bottomrule
\end{tabular}
\end{table}

\begin{table}[t]
\caption{RQ1 across the full $4\times3$ load grid (\texttt{code}). }
\label{tab:fullgrid}
\begin{tabular}{ccccc}
\toprule
$B$ & $\lambda$ & \dw & \dwe & \Cw change \\
\midrule
8  & 2  & 0.879 & 0.971 & $-76\%$ \\
8  & 4  & 0.607 & 0.750 & $-72\%$ \\
8  & 12 & 0.846 & 0.948 & $-70\%$ \\
16 & 2  & 0.901 & 0.985 & $-75\%$ \\
16 & 4  & 0.798 & 0.947 & $-61\%$ \\
16 & 12 & 0.674 & 0.880 & $-87\%$ \\
24 & 2  & 0.897 & 0.984 & $-73\%$ \\
24 & 4  & 0.808 & 0.930 & $-74\%$ \\
24 & 12 & 0.656 & 0.873 & $-78\%$ \\
32 & 2  & 0.877 & 0.968 & $-80\%$ \\
32 & 4  & 0.782 & 0.919 & $-79\%$ \\
32 & 12 & 0.587 & 0.882 & $-94\%$ \\
\midrule
\multicolumn{2}{c}{\textbf{mean}} & \textbf{0.776} & \textbf{0.920} &
\textbf{$-76\%$ (med.)} \\
\bottomrule
\end{tabular}
\end{table}

\subsubsection{Cross-model validation: three structurally different MoEs}
\label{sec:crossmodel}
To test whether the mechanism is specific to one model, we repeated the core
measurement on \texttt{GLM-4.7} and \texttt{gpt-oss}. The three targets differ
by ${\sim}7\times$ in activated-expert count and cover strong-to-weak draft
acceptance (Table~\ref{tab:span}). gpt-oss is the stress test: it activates
the fewest experts and its draft is weakly accepted, so its trees are small
and width barely diversifies routing ($\Eexp$ moves $23.7\to27.3$ across width).
If the expert term still explains its cost, the mechanism is not an artifact
of large expert pools or high acceptance.

\begin{table}[t]
\caption{Three MoE targets varying in activated experts}
\label{tab:span}
\begin{tabular}{lcc}
\toprule
Target & distinct experts & draft accept length \\
\midrule
Qwen3-30B-A3B & ${\sim}45$--$92$ & ${\sim}2.6$ (strong) \\
GLM-4.7-Flash & ${\sim}19$--$56$ & ${\sim}1.6$--$2.3$ (medium) \\
gpt-oss       & ${\sim}13$--$29$ & ${\sim}1.2$--$1.5$ (weak) \\
\bottomrule
\end{tabular}
\end{table}

\begin{figure*}[t]
\centering
\includegraphics[width=0.85\textwidth]{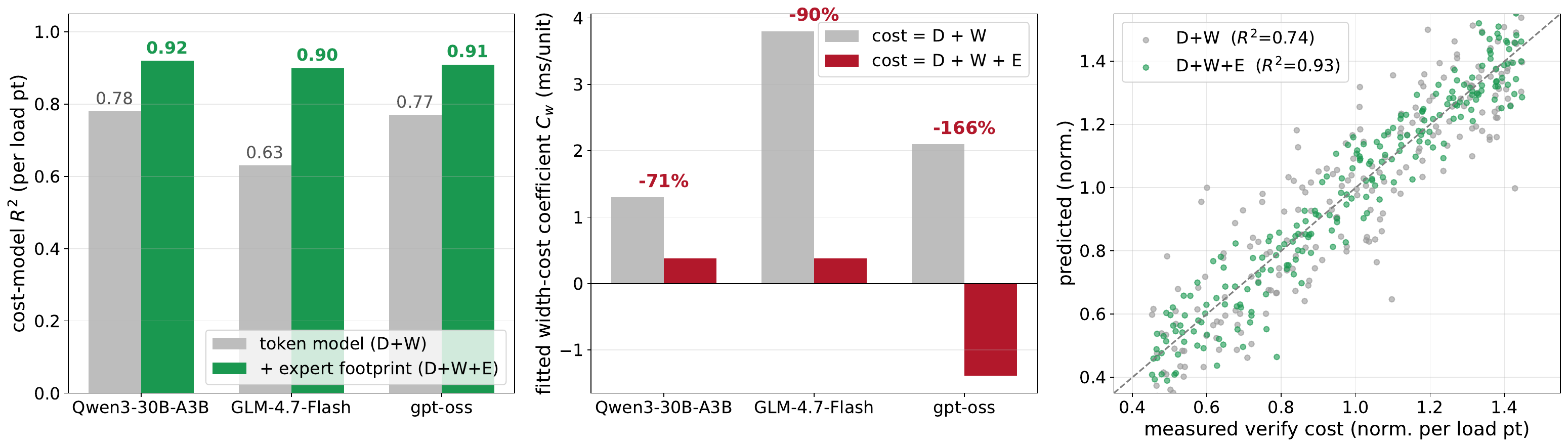}
\caption{\textbf{RQ1.} Token-only cost-model fit across the dense and MoE targets.}
\label{fig:rq2}
\end{figure*}

The result holds on all three (Figure~\ref{fig:rq2},
Table~\ref{tab:crossmodel}): across each model's measured load points, the
affine token model leaves a large residual that the single expert-footprint
term recovers to $\Rsq\approx0.90$--$0.95$, and the fitted width-cost
coefficient collapses to ${\approx}0$ (or negative, from $W$--$\Eexp$
collinearity---width carries no independent cost once experts are counted) in
every case. That the effect survives on gpt-oss---fewest experts, weakest
acceptance, smallest trees---is the strongest single piece of evidence that
it is architectural.

\begin{table}
\small
\caption{RQ1 cross-model summary.}
\label{tab:crossmodel}
\begin{tabular}{lccc}
\toprule
Model (measured span) & \dw & \dwe & $\Delta$\Rsq \\
\midrule
Qwen3-30B-A3B  & 0.776 & \textbf{0.920} & $+0.144$  \\
GLM-4.7-Flash  & 0.632 & \textbf{0.903} & $+0.271$  \\
gpt-oss & 0.765 & \textbf{0.913} & $+0.148$ \\
\bottomrule
\end{tabular}
\end{table}


\begin{tcolorbox}[colback=gray!5, colframe=black!60, boxrule=0.5pt,
                  left=6pt, right=6pt, top=4pt, bottom=4pt]
\textbf{Finding 1.} The residual identified in \S\ref{sec:motivation} is
explained by a single measured, physically-grounded variable---the
distinct-expert footprint---which reveals that the MoE ``width penalty'' is
largely expert-activation cost.
\end{tcolorbox}

\subsection{The Footprint is Load-Dependent (RQ2)}
\label{sec:load}

We assumed $\Eexp$ is a property of tree shape. It is not. Measured across the
load grid, $\Eexp$ rises monotonically with load at \emph{every} $(D,W)$
cell---e.g.\ at $D{=}1,W{=}1$: $18.5$ (light) $\to 22.4$ (mid) $\to 57.7$
(heavy) on Qwen.

\begin{figure*}[t]
\centering
\includegraphics[width=0.85\textwidth]{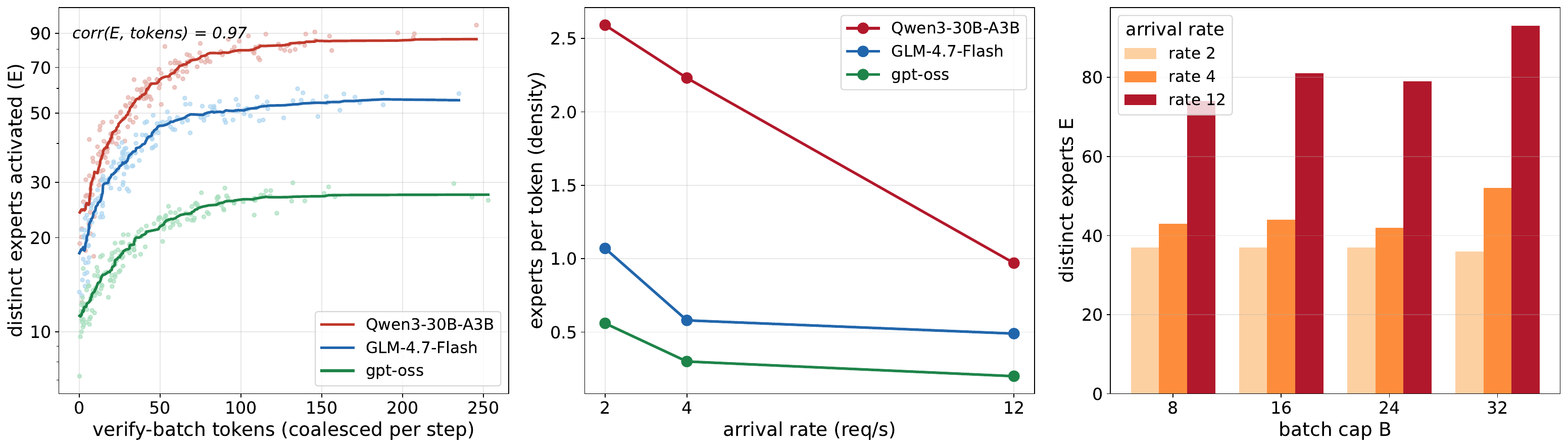}
\caption{The expert footprint is load-dependent, driven by verify-batch coalescing and saturating toward the expert ceiling}
\label{fig:rq3}
\end{figure*}

The mechanism is \textbf{verify-batch coalescing, not routing diversification},
and Figure~\ref{fig:rq3} establishes it in three views. The left panel plots the
footprint $\Eexp$ against the number of tokens coalesced into a verify step:
$\Eexp$ rises steeply at first and then flattens toward each model's expert
ceiling, and the points from all operating points collapse onto a single
saturating curve (correlation $0.97$ between $\Eexp$ and verify-batch tokens).
This says the footprint is governed by \emph{how many tokens share a verify
step}, not by the tree shape that produced them. Load supplies those tokens:
raising the arrival rate widens the admission window, so more concurrent
requests' verify steps batch together and the mean verify-batch token count
climbs (e.g.\ $4.6\to25.9$ at a fixed $(D,W)$ cell), mechanically activating more
experts.

The middle panel rules out the competing explanation---that higher load makes
each token route to \emph{new} experts (diversification). If that were the cause,
the experts-per-token density would stay flat; instead it falls monotonically
with load (Qwen grid-mean $2.6\to2.23\to0.97$). Each additional coalesced token
increasingly re-hits an already-active expert, which is the signature of
saturation toward the expert ceiling, not of per-token diversification. This is
exactly the concave, ceiling-bounded behavior Proposition~\ref{prop:sat}
predicts.

The right panel isolates \emph{which} load variable drives the footprint. On
Qwen, where we sweep the batch cap independently, $\Eexp$ is essentially flat
across batch caps at a fixed rate but steps up with rate: it correlates $0.80$
with arrival rate and only $0.01$ with the batch cap. The footprint is therefore
\emph{arrival-rate driven via coalescing}---set by how many requests are actually
in flight, not by the admission ceiling.

\paragraph{Modeling consequence.}
Because $\Eexp$ varies with load far more than with shape, a single global
$\Tstep \sim D{+}W{+}E$ fit across all operating points lets the load-driven
$\Eexp$ variance swamp the $D$ and $W$ terms, and---once coefficients are
constrained non-negative to stay physical---one intercept cannot span the
${\sim}4\times$ range in absolute verify latency between light and heavy load.
The cost model must therefore be fit \emph{per operating point}, which is what the
tree-shaping method does.

\paragraph{Cross-model replication.}
The same coalescing signature---$\Eexp$ rising with rate and tracking
verify-batch tokens, density falling toward the ceiling---appears on all three
MoE targets (Figure~\ref{fig:rq3}, all panels), despite their absolute expert
counts differing by ${\sim}7\times$. The mechanism is thus architectural, not a
property of one model's expert pool.

\begin{tcolorbox}[colback=gray!5, colframe=black!60, boxrule=0.5pt,
                  left=6pt, right=6pt, top=4pt, bottom=4pt]
\textbf{Finding 2.} The footprint is governed by load as well as tree shape,
through continuous-batching coalescence, on all three MoE targets. It is stable
and monotone enough to model, but only per operating point---not as one global
linear law.
\end{tcolorbox}

\subsection{Cost-Model-Driven Tree Shaping (RQ3)}
\label{sec:picker}
We evaluate the method of \S\ref{sec:method}, realized as
\texttt{pick\_tree}$(B,\lambda)$. 
We fit $\Tstep \sim D{+}W{+}E$ per load point (non-negative
least squares at heavy load, where collinearity otherwise yields unphysical
negative coefficients) and build \texttt{pick\_tree}$(B,\lambda)$: start from
the smallest tree and greedily grow whichever axis has the larger marginal
accepted-length-per-marginal-cost under the load point's fitted model,
stopping when neither axis's marginal exceeds the tree's current average.



\begin{figure*}[t]
  \centering
  \includegraphics[width=0.85\textwidth]{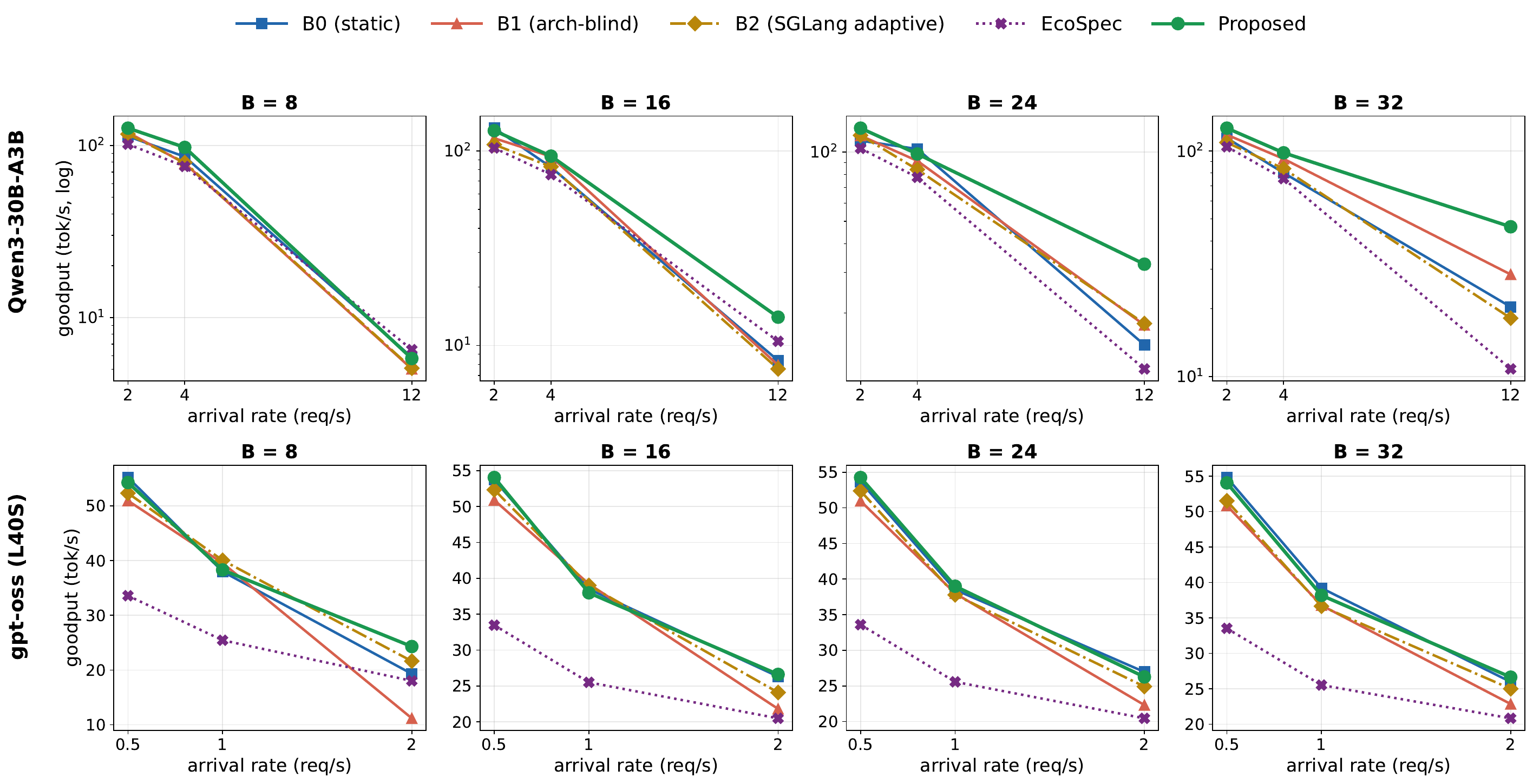}
  \caption{Per-request decode goodput (tokens/s) versus arrival rate for four
  tree-shaping policies.
  \emph{Top:} Qwen3-30B-A3B,
  \emph{Bottom:} gpt-oss on an L40S.}
  \label{fig:goodput}
\end{figure*}

Figure~\ref{fig:goodput} reports per-request decode goodput across the load grid
for two MoE targets: Qwen3-30B-A3B (top row) and gpt-oss on an L40S (bottom row),
one panel per batch cap $B$, with arrival rate on the $x$-axis. The two targets
probe complementary regimes. On Qwen (top), the hardware has headroom for
speculation, and the proposed cost-model-driven shaping (green) attains the
highest goodput at nearly every operating point, with the margin widening as load
grows: at $B{=}32,\lambda{=}12$ it reaches $46.2$ tok/s against $29.1$ for the
architecture-blind budget (B1), $20.4$ for the static default (B0), and $18.5$ for
SGLang's built-in adaptive speculation. The only point where the proposed method
trails is $B{=}16,\lambda{=}12$ ($14.1$ vs.\ B1's $14.6$, a $3\%$ gap), where the
per-operating-point fit mis-ranks two near-tied shapes under heavy-load timing
noise. Notably, SGLang's own adaptive speculation (gold) tracks the bottom of the
grid throughout, indicating that the serving stack's default adaptation does not
recover the headroom an expert-aware cost model exposes.
EcoSpec (purple) also trails on Qwen --- at $B{=}32,\lambda{=}12$ it reaches
only $10.8$ tok/s, less than a quarter of the proposed method's $46.2$ ---
despite being expert-footprint-aware in its own right: it prunes draft
tokens that would touch new experts, reusing experts already covered by the
verify batch~\cite{xie2026less}. The gap is one of granularity, not
footprint-blindness. EcoSpec's cost-aware pruning operates \emph{within} a
fixed tree shape and is not conditioned on serving load, so as $B$ and
$\lambda$ grow it keeps pruning toward the same reused-expert set regardless
of whether the operating point calls for a shallower/narrower tree
altogether. \dwe's picker instead re-solves $(D,W)$ at each $(B,\lambda)$
operating point (\S\ref{sec:design-sep}), so it can shrink the tree under
heavy load rather than merely economizing experts within a tree sized for a
lighter one. This suggests token-level expert-reuse pruning and
system-level tree-shape selection are complementary rather than
substitutes

The bottom row stresses the opposite regime: on the smaller L40S, speculation has
little headroom and admission delay dominates. At light load ($\lambda\le1$) all
policies converge---speculation neither helps nor hurts---and the proposed method
matches the static default rather than degrading it. Only at $\lambda{=}2$ do the
policies separate, and there the architecture-blind budget collapses (e.g.\ to
$11.3$ tok/s at $B{=}8$, roughly half the proposed method's $24.3$) because its
token-count cost model over-sizes trees the hardware cannot serve, whereas the
proposed method stays at the achievable frontier. Together the two rows show that
expert-aware shaping captures the available speedup when headroom exists and does
no harm when it does not, while a token-count budget mis-sizes trees precisely
when resources are tight.
EcoSpec again trails every baseline throughout, by a wider margin than on
Qwen: at $B{=}8,\lambda{=}0.5$ it reaches $33.6$ tok/s against $50$--$55$
tok/s for the other four methods, and the gap persists at every load point.
The granularity mismatch described in \S\ref{sec:load} is sharper here:
gpt-oss's smaller activated-expert count (\S\ref{sec:setup}) gives EcoSpec's
token-level expert-reuse pruning less to work with --- there are simply fewer
distinct experts to avoid touching --- while it still lacks any
load-conditioned $(D,W)$ selection to fall back on.

\begin{tcolorbox}[colback=gray!5, colframe=black!60, boxrule=0.5pt,
                  left=6pt, right=6pt, top=4pt, bottom=4pt]
\textbf{Finding 3.} Selecting the draft-tree shape from the expert-footprint
cost model improves per-request goodput at every load point---up to $2\times$
over a static default and up to $+63\%$ over an architecture-blind token-count
budget---with the gain widening under load and attributable to the expert term,
not to adaptivity alone. Where hardware leaves no headroom for speculation, the
same policy stays at the achievable frontier while the token-count budget
over-sizes trees and collapses.
\end{tcolorbox}

\subsection{ Generalization of the cost-model-driven Tree Shaping (RQ4)}
To test whether the cost model is merely overfit to the batch sizes
and rates used for calibration, we freeze every fitted quantity and
reuse it, without refitting, at six previously unseen operating
points: batch caps $B\in\{64,128\}$ --- 2--4$\times$ larger than
anything in the fitting data --- crossed with arrival rates
$\{5,10,15\}$ req/s.
 
\begin{figure}[t]
\centering
\includegraphics[width=\columnwidth]{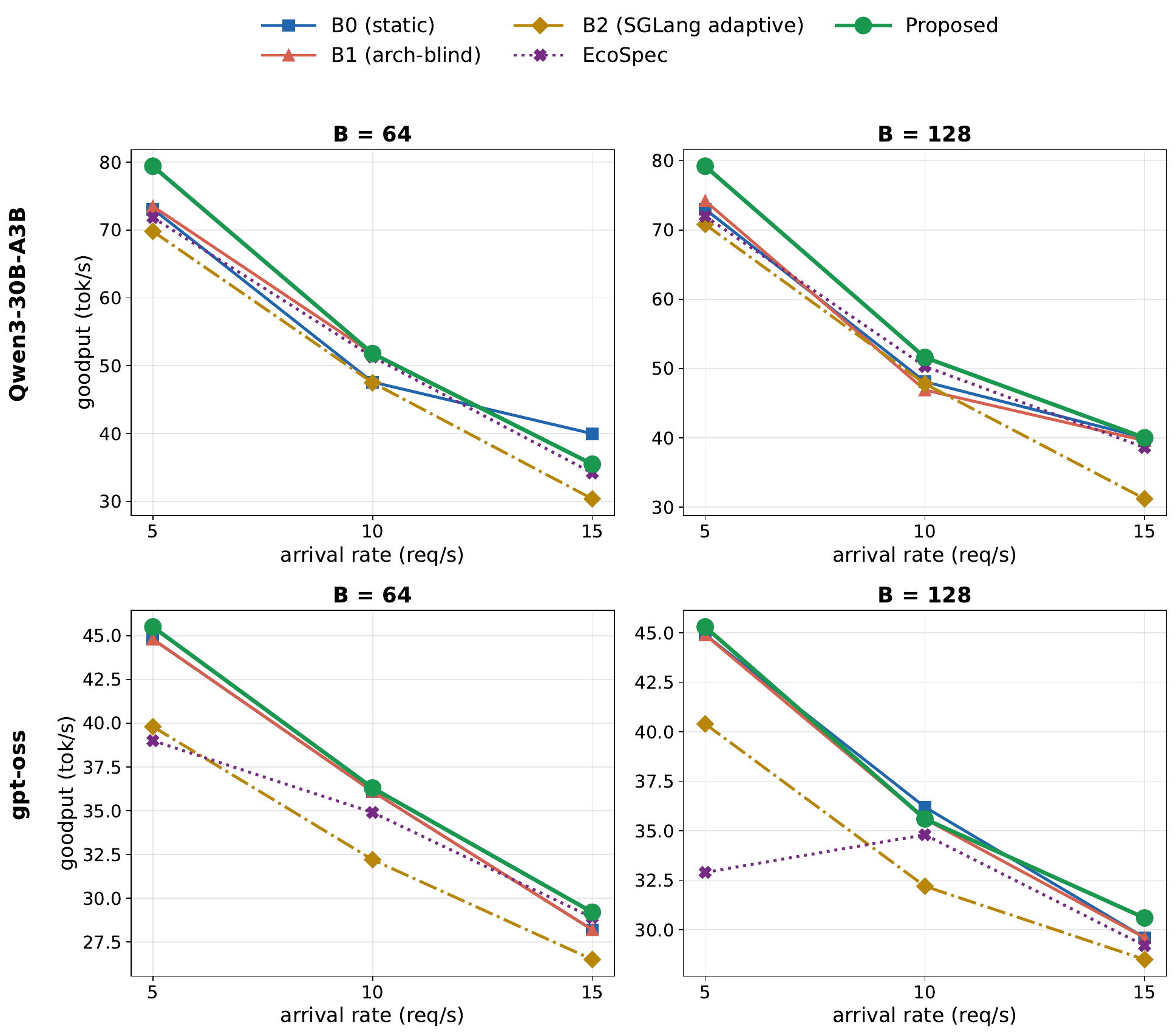}
\caption{Goodput at six unseen operating points ($B{=}64,128 \times$
rate $\{5,10,15\}$) for Qwen3-30B-A3B (top) and gpt-oss (bottom), using cost
coefficients frozen.}
\label{fig:rq4}
\end{figure}

Figure~\ref{fig:rq4} shows that the frozen-coefficient selection rule
transfers cleanly across this $2$--$4\times$ scale shift: Proposed matches or
leads every other method at 8 of the 12 (model, load-point) combinations and
ties for best at 2 more, with only two minor exceptions --- B0 edges it out
by $0.6$--$4.5$ tok/s at the heaviest Qwen load ($B{=}64$, rate$=15$) and at
one moderate gpt-oss point ($B{=}128$, rate$=10$), both cases where the
static baseline's fixed shape happens to already sit near-optimal for that
specific point. B1 (arch-blind) and B2 (SGLang, genuinely live-adaptive) show
no such consistency, trailing Proposed by a wide margin at low-to-moderate
load on both models despite B2 actively re-tuning its depth online. B3
(EcoSpec) is competitive only at the lightest Qwen points and falls behind
markedly on gpt-oss. Since none of these operating points were used to fit
the cost model, this is direct evidence against the "online is illusion"
concern: what generalizes is not a memorized $(D,W)$ setting for a specific
batch size, but the structural cost--footprint relationship itself, which
extrapolates well beyond the regime it was estimated in.

\begin{tcolorbox}[colback=gray!5, colframe=black!60, boxrule=0.5pt, left=6pt, right=6pt, top=4pt, bottom=4pt]
\textbf{Finding 4.} Cost-model coefficients frozen from the original
fitting regime transfer to unseen operating points $2$--$4\times$ larger in
batch size; Proposed leads or ties every baseline at 10 of 12 (model,
load-point) combinations without any refitting, while B2 (SGLang), which
\emph{does} re-optimize online, does not close the gap. Generalization comes
from the cost--footprint structure, not from memorized $(D,W)$ settings.
\end{tcolorbox}
\section{Related Work}
\label{sec:related}

\paragraph{Adaptive draft-tree construction.}
EAGLE-2~\cite{eagle2} replaces EAGLE's static draft tree with a
context-aware one, expanding branches greedily by the draft model's own
per-token confidence and pruning low-probability paths before verification;
EAGLE-3~\cite{eagle3} extends this with multi-layer feature fusion to
sharpen those confidence estimates. Sequoia~\cite{sequoia} instead treats
tree construction as an offline combinatorial optimization, using dynamic
programming to size a tree to a given hardware's compute/token budget and
target acceptance-rate distribution. SpecInfer~\cite{specinfer} builds
trees from small draft models and verifies them jointly against
the target model using a tree-based speculative sampling scheme, again
under a fixed token budget. All four treat the draft tree as something to
size well \emph{within} a token or compute budget that is itself taken as
given, are agnostic to serving load, and --- critically for our
setting --- price that budget purely in token count. None model how the
tree's shape changes the \emph{set} of experts a verify batch activates on
an MoE target. We are complementary: our contribution is not a new
tree-construction heuristic but a corrected cost model.

\paragraph{SLO- and load-aware speculative serving.}
AdaServe~\cite{adaserve} is the closest prior system: it performs
SLO-customized speculative decoding, constructing per-request token trees
under a global hardware \emph{token} budget to meet heterogeneous TPOT
SLOs, adapting depth and width online as the number of active requests
changes. SGLang's built-in adaptive speculation (our B2 baseline,
\S\ref{sec:baselines}) similarly adjusts speculation parameters at runtime
from observed acceptance rates and batch occupancy. Both share the
assumption we target: their adaptation signal is expressed in tokens, and
both are evaluated primarily on dense targets.
\S\ref{sec:load} and \S\ref{sec:picker} show this signal is insufficient
once the target is MoE --- it mis-prices a tree shape by exactly the amount
its expert footprint diverges from what a token count predicts. An
expert-footprint-aware term is a drop-in addition to either system's
adaptation loop, not a replacement for it.

\paragraph{Cost-aware speculative decoding for MoE}
Several recent works price expert activation in MoE speculation,
differing from ours in \emph{which} quantity they adapt.
EcoSpec~\cite{xie2026less}
works at \emph{token-selection} granularity: within a fixed tree, it
prunes candidate tokens whose acceptance probability does not justify
the \emph{new} experts they would add to a per-batch expert buffer.
Cascade~\cite{saxena2025utility} adapts the scalar speculation length
$K$ online from a measured utility ratio. EVICT~\cite{pan2026making} truncating an already-drafted tree to the prefix
maximizing estimated accepted length over an offline-profiled cost
$C(k)$. All three adapt a scalar --- pruned tokens, $K$, or tree size
$k$ --- against a cost indexed by that scalar alone, none conditioned on
serving load: $C(k)$ is profiled per tree size and cannot track the
verify-cost swing coalescing induces between light and heavy load
(\S\ref{sec:load}). Our contribution operates one level up: we model how
the footprint depends on tree \emph{shape} $(D,W)$
(\S\ref{sec:design-cost}) and re-solve for $(D,W)$ at each operating
point (\S\ref{sec:design-sep}). These are complementary; combining
within-tree pruning with load-conditioned shape selection is natural
future work.

\section{Discussion}
\label{sec:discuss}

\paragraph{Cost models are load-bearing infrastructure.}
Every adaptive speculation policy---dynamic tree construction, SLO-aware
budgeting, confidence gating---is only as good as the verify-cost model it
optimizes against, and that model has silently inherited a dense-era
assumption. Our results show that on MoE the correct complexity variable is
architectural (the activated-expert set) rather than data-structural (token
count). Because the footprint is measurable and monotone in the coalesced
verify-batch token count, the correction is a single additive term
rather than a new framework: methods that today allocate a token
budget can allocate a footprint budget with minimal change.

\paragraph{Why the correction matters most under load.}
The three results compose into one operational statement. The token model's
error is largest at high arrival rate (\S\ref{sec:motivation}); the footprint
that explains that error is itself driven up by load through verify-batch
coalescing (\S\ref{sec:load}); and the corrected model's benefit concentrates
at heavy load (\S\ref{sec:picker}). These are not three coincidences but one
mechanism seen from three angles: as load rises, more tokens coalesce into
each verify step, activating more experts, and a cost model blind to experts
mis-prices trees exactly when the system is most contended and the decision
matters most.

\paragraph{Generality and scope of the claim.}
The mechanism follows from the grouped-GEMM structure common to MoE
implementations, and it replicates across three targets spanning ${\sim}7\times$
in activated-expert count and strong-to-weak draft acceptance, including a
model (\texttt{gpt-oss}) whose small expert pool and weak drafter make it the
least favorable case. This is evidence that the effect is architectural rather
than an artifact of scale or drafter quality. We nonetheless treat the
\emph{magnitude} under other expert counts, \texttt{top-k} settings, and
hardware as open; the qualitative claim---token count is
the wrong cost variable for MoE---is what we establish.


\section{Threats to Validity}
\label{sec:limits}
 
\paragraph{Unmodeled within-footprint variation.} $\Ce\Eexp$ treats every
activated expert as contributing an equal, fixed staging cost $\gamma$,
independent of how many tokens it receives. Tokens-per-expert, load
imbalance, and expert identity (weight-cache residency) may each modulate
the true cost beyond what distinct-expert count captures. We did not
isolate these confounds with controlled microbenchmarks --- holding total
token count fixed while varying tokens-per-expert or load skew --- so we
cannot rule out that a richer statistic, such as a histogram of per-expert
token counts rather than the scalar cardinality $\Eexp$, would fit verify
cost better. We adopt the scalar form because online $(D,W)$ selection
requires a single fast-to-evaluate term (\S\ref{sec:design-sep}); any
richer statistic would need to preserve that property to serve as a
drop-in replacement.
 

\section{Conclusion}
\label{sec:concl}
Speculative-decoding serving systems price draft trees in tokens. We showed
that this price is wrong for Mixture-of-Experts targets: the verify cost is set
by the tree's expert-activation footprint, not its token count. Measuring the
footprint directly---including the rejected candidates existing telemetry
discards---a single expert term explains the token model's residual on three
MoE architectures spanning ${\sim}7\times$ in activated-expert count, lifting
within-operating-point \Rsq to $\approx0.90$--$0.95$ and revealing the apparent
``width penalty'' as expert-activation cost. We further characterized the
footprint as load-dependent through verify-batch coalescing, and used the
corrected model to drive a tree-shaping method that, evaluated across MoE
targets and hardware against static and adaptive baselines, improves goodput
under load by up to $2\times$ over a best static and $63\%$ over an
architecture-blind budget while doing no harm where hardware leaves no headroom.
Cost models are load-bearing infrastructure for adaptive speculation; MoE needs
an expert-aware one.

The cost model targets the common
uniform-depth, uniform-width draft tree and single-GPU deployment --- extending
it to non-uniform trees, multi-GPU expert-parallel serving, and draft
mechanisms beyond EAGLE3 are natural next steps, as is
studying its interaction with the serving stack's own batching and
admission control.

\clearpage
\bibliographystyle{ACM-Reference-Format}
\bibliography{refs}


\end{document}